%% file: main.tex
\documentclass[11pt]{article}
\usepackage{yandex-research}

\usepackage{amsmath,amssymb,amsthm}
\usepackage{booktabs,array}
\usepackage{microtype}
\usepackage{enumitem}
\usepackage[section,above]{placeins}
\setlist{leftmargin=*,topsep=2pt,itemsep=3pt,parsep=0pt,partopsep=0pt}

\hypersetup{
  pdftitle={Mixing Beats Cross-Fitting: Multiview Ensembles for Multimodal Tabular Learning},
  pdfauthor={Renat Sergazinov, Georgii Bulgakov, Artem Babenko}
}

\theoremstyle{plain}
\newtheorem{theorem}{Theorem}[section]
\newtheorem{proposition}[theorem]{Proposition}

\title{Mixing Beats Cross-Fitting:\\Multiview Ensembles for\\Multimodal Tabular Learning}
\author{Renat Sergazinov\textsuperscript{1,$\dagger$},\enspace
  Georgii Bulgakov\textsuperscript{1,2},\enspace
  Artem Babenko\textsuperscript{1,3}}
\affiliations{\textsuperscript{1}Yandex Research,\enspace
  \textsuperscript{2}BRAInLab,\enspace
  \textsuperscript{3}HSE University}

\begin{document}
\maketitle
\begingroup
\renewcommand{\thefootnote}{\fnsymbol{footnote}}
\footnotetext[2]{Corresponding author: \href{mailto:mc.sergazinov@gmail.com}{\nolinkurl{mc.sergazinov@gmail.com}}.}
\endgroup

\begin{abstract}

In multimodal tabular learning, image and text columns are encoded with pretrained encoders, and the embeddings are then passed to a tabular head. Recent work has shown that fine-tuning the encoders on the target often improves performance. However, fine-tuning the encoder on the same set as the downstream tabular head introduces a distribution shift: the encoder overfits the training labels, so the head is fit on embeddings that are more predictive than the ones it sees at test time. Out-of-fold cross-fitting, which is the standard remedy for such leakage, does not carry over to embeddings, because separately tuned encoders embed rows into different spaces. We propose MMView for ensemble-based tabular heads such as tabular foundation models. Each member of the ensemble receives its embeddings either from a layer of the frozen encoder or from one of several LoRA adapters fine-tuned jointly in a single run. On the recent MulTaBench benchmark of image--text--table datasets, our method sets a new state-of-the-art and expands the cost--accuracy frontier.

\end{abstract}

\begin{paperlinks}
\paperlink[github.com/yandex-research/mmview]{Code}{https://github.com/yandex-research/mmview}
\end{paperlinks}

\section{Introduction}

Many production tables mix numeric and categorical columns with free text and images: marketplace listings \citep{kaggle_mercari,kaggle_avito}, pet adoption profiles \citep{kaggle_petfinder} and fashion catalogs \citep{kaggle_hm}. A standard pipeline embeds the texts and images with pretrained encoders and passes the embeddings, together with the other columns, to a tabular model (head). The encoder can be used frozen or first fine-tuned on the target task, e.g., with LoRA \citep{lora2021}. Fine-tuned features usually beat frozen ones \citep{yosinski2014transferable,peters2019tune}, and the MulTaBench benchmark \citep{multabench2026} reports the same for multimodal tables.

We find that the encoder fine-tuning pipeline has a flaw. Fine-tuned embeddings are learned on the same samples used to fit the tabular head. Even heavily regularized encoders still memorize training labels and suffer from large variance. Thus, overfitting creates a distribution shift in embedding quality between train and test, degrading the performance of the tabular head.

The textbook remedy for this kind of leakage is out-of-fold cross-fitting: split the training rows into folds and embed each fold with an encoder that has not seen it. However, applying cross-fitting to pretrained encoders is non-trivial. First, the output of the encoder is an embedding, and embedding geometry can drift between different fine-tuned versions \citep{kornblith2019similarity, mehrer2020individual}. In our experiments a simple classifier can tell which encoder embedded a row (AUC 0.92). Further, each fold trains on a smaller split which increases an already large fine-tuning variance. Finally, cross-fitting multiplies the computation cost.

We take a different route and use the fact that modern tabular heads are already ensembles. Our method, MMView, gives each member of the ensemble its own view of the text and image columns: $K$ members read a separately fine-tuned LoRA adapter, and the remaining members read different layers of the frozen encoder. Intuitively, frozen views anchor the ensemble against the distribution shift that fine-tuned views introduce. Training several LoRA adapters instead of one averages out the seed-to-seed variance of fine-tuning, and a cached, packed LoRA implementation trains all of them in a single run. Combining the two families also makes the ensemble predictions less correlated and correspondingly boosts its performance.

\begin{figure}[t]
  \centering
  \includegraphics[width=0.74\linewidth]{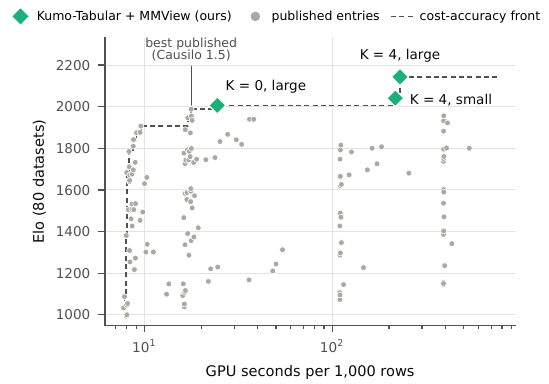}
  \caption{Elo against cost on the 80 MulTaBench datasets. Grey points are the 146 published entries, and diamonds are Kumo-Tabular with MMView: frozen multiview ($K=0$) with the large encoders, and $K=4$ with the small and the large encoders. All three lie on the cost--accuracy front. Costs are GPU seconds per 1,000 rows as recorded (Section~\ref{sec:setup}, Appendix~\ref{app:cost}).}
  \label{fig:pareto}
\end{figure}

We evaluate on MulTaBench, a benchmark of 80 image--text--table datasets with its official protocol. Our multiview approaches add new points to the cost--accuracy Pareto front (Figure~\ref{fig:pareto}). Our ensemble on diverse frozen layer embeddings alone beats the single fine-tuned baseline in 69\% of the comparisons at 6--17\% of its GPU time. Further, an ensemble over a mixture of fine-tuned and frozen views sets a new state-of-the-art in Elo score.

Our contributions are as follows.
\begin{enumerate}
	\item We observe that even heavily regularized fine-tuning of pretrained encoders can still overfit the dataset. For any model that is then fit on the same set using the extracted embeddings, this naturally creates a distribution shift.
	\item We propose MMView. Given a fixed fine-tuning budget $K$, it tunes an individual LoRA adapter for each of $K$ estimators. The remaining estimators are fit on different frozen layers of the encoder. To amortize the cost of tuning multiple LoRA adapters, we propose to use a GPU-friendly cached packed LoRA implementation.
	\item Our method achieves state-of-the-art performance on MulTaBench, and its variants expand the cost--accuracy Pareto front.
\end{enumerate}

\section{Related work}
\label{sec:related}

\paragraph{Multimodal tabular learning.} The common pipeline embeds each text or image column with a pretrained encoder and passes the embeddings to a tabular model. The multimodal AutoGluon predictor automates it \citep{shi2021multimodal}. CARTE \citep{kim2024carte}, TabSTAR \citep{arazi2025tabstar} and ConTextTab \citep{spinaci2025contexttab} build text into the tabular model itself and do not cover images. CoMET concatenates the outputs of frozen per-modality encoders as the input of a tabular foundation model \citep{comet2026}, and MMPFN trains a projector and fine-tunes TabPFN \citep{mmpfn2026}. \citet{grinsztajn2023vectorizing} and \citet{arazi2025tabstar} collect text--tabular datasets. MulTaBench \citep{multabench2026} curates image--text--table datasets and establishes the first benchmark of tabular multimodal methods. On MulTaBench, each tabular head is fit on the embeddings of a single encoder, either frozen or fine-tuned on the same train set as the tabular head. The main shortcomings of this approach are that it does not account for the train--test shift in embedding quality that fine-tuning induces, does not hedge against the seed-to-seed variance of fine-tuning, and does not utilize the ensemble nature of tabular heads.

\paragraph{Generalization of fine-tuned encoders.} With the growth of large pretrained encoders, there is an increasing focus on how well fine-tuned models generalize. Many approaches aim to preserve the pretrained features during fine-tuning, e.g., by fitting a linear probe before fine-tuning all parameters \citep{kumar2022finetuning} or by constraining how far the features may move \citep{tian2023tpgm}. Another line of work, particularly relevant to our study, relies on ensembling: these methods average the outputs of differently fine-tuned models \citep{kumar2022calibrated}, ensemble the weights of fine-tuned and zero-shot variants of the pretrained model \citep{wortsman2022robust,wortsman2022soups,rame2023ratatouille}, or, as in LEVI \citep{roh2024levi}, ensemble the intermediate layers of the pretrained model with a small task-specific model. Compared to these studies, which target out-of-distribution test data, we show that fine-tuning can harm the tabular head that consumes the embeddings even on in-distribution test data, and we use the ensemble that the head already contains instead of training or merging additional models.

\paragraph{Training many LoRA adapters at once.} Several LoRA adapters of one backbone can be trained or served together by stacking their low-rank factors along a new axis \citep{ye2023mlora,sheng2024slora,chen2024punica}, and LoRA ensembles have been used for uncertainty \citep{wang2023lora,halbheer2024lora}. Separately, when only the upper layers of a network are trained, the output of the frozen lower layers can be computed once and reused \citep{he2021pipetransformer,wang2023egeria,sung2022lst}. We combine the two approaches and introduce cached packed (tensorized) LoRA ensemble.

\section{Method}
\label{sec:method}

We consider multimodal tabular datasets with native tabular columns, one or more text or image columns, and a target. Each text or image column is embedded by a pretrained encoder, and a tabular model, the \emph{head}, is fit on the native columns together with the embeddings. Under the MulTaBench protocol, the encoder is used either frozen or fine-tuned on the target with LoRA. We refer to the latter, a single fine-tuned encoder shared by all members of the tabular ensemble, as the \emph{fine-tuned baseline}.

Most target datasets are substantially smaller than the pretraining corpus of the encoder. To limit overfitting, we therefore follow MulTaBench and use a heavily regularized fine-tuning recipe: rank-16 LoRA on only the last 3 transformer blocks, with weight decay, dropout, and early stopping (full hyperparameters in Appendix~\ref{app:hp}). Using this recipe, we fine-tune 8 LoRA adapters per dataset fold (80 datasets, 6 folds each) that differ only in the seed. To test the claims in this section, we use \emph{linear probing}. For each of them, we take the last-layer embedding and fit a linear probe (ridge or logistic regression) on the training rows and score it on the test rows.

\subsection{Pitfalls of fine-tuning the encoder}
\label{sec:memorization}

In a typical setup, we fine-tune the encoder on the same rows that we subsequently use for fitting the tabular head. The head is therefore fitted, or in the case of an in-context model conditioned, on embeddings that have been moved toward their own labels, and is evaluated on test embeddings that have not. The regularization above only partially limits this effect. To check how much overfitting remains, we compare the training and test scores using linear probing.

\begin{figure}[t]
  \centering
  \includegraphics[width=\linewidth]{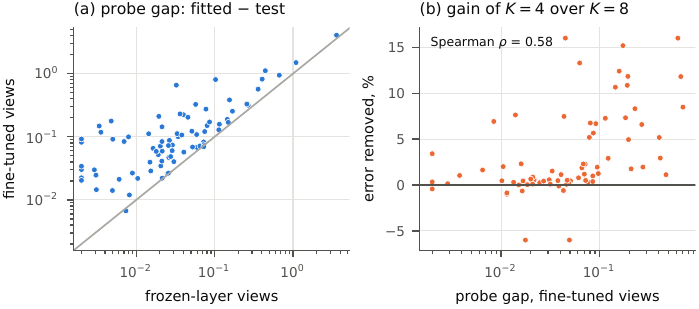}
  \caption{(a) Probe gap, the score of a linear probe on the rows it was fitted on minus its score on the test rows, for fine-tuned views against frozen-layer views (one point per dataset, small encoders, with values below $2\cdot10^{-3}$ drawn at the axis edge). The gap is larger for the fine-tuned views on 78 of 80 datasets. (b) The share of error that mixing frozen views into a head with only fine-tuned views removes ($K=4$ against $K=8$, TabICLv2) grows with the probe gap of its fine-tuned views.}
  \label{fig:memorization}
\end{figure}

We define the \emph{probe gap} of a view as the linear probe's score on the training rows minus its score on the test rows. Scores are oriented so that higher is better: ROC-AUC, $1-$log loss, and $1-\mathrm{RMSE}/\mathrm{sd}(Y)$. We compute the gap for every view of every dataset fold: the 8 fine-tuned embeddings and the 8 (2 for images) frozen layer embeddings, 6,240 probes in total. Fine-tuning widens the gap: the median is 0.090 for fine-tuned views versus 0.036 for frozen-layer views. Head-to-head, fine-tuned views have the larger gap on 78 of 80 datasets (Figure~\ref{fig:memorization}a). Relative to the frozen last layer, fine-tuning raises the probe score by a median of 0.092 on the training rows but only 0.031 on the test rows, so about $2/3$ of the improvement it shows on its own training rows does not transfer to new rows.

\paragraph{Theoretical analysis.} To understand the mechanism by which the probe gap becomes test error of the head, we analyze a scalar linear model. Let the target be $y = s + e$, with signal $s$ predictable from the text or image and independent label noise $e$ (variances $\sigma_s^2$ and $\sigma_e^2$). A frozen encoder outputs $z = s + \xi$, where $\xi$ is approximation error with variance $\sigma_\xi^2$, independent of $s$ and $e$. A fine-tuned encoder outputs $\tilde z = s + \gamma e + \xi$ on its training rows and $z$ on new rows, with memorization level $\gamma\in[0,1]$. The head is a linear predictor $\hat y = \beta z$ whose slope $\beta$ is fitted by least squares on the training rows. We work in the large-sample limit and write $R_{\mathrm{train}}(\gamma)$ and $R_{\mathrm{test}}(\gamma)$ for the head's mean squared error on the training rows and on a new row.

\par\medskip\noindent\begin{minipage}{\linewidth}
\begin{proposition}[Memorization biases the head]
\label{prop:mem}
Assume $\sigma_s^2,\sigma_e^2,\sigma_\xi^2>0$ and let $\beta^\star=\sigma_s^2/(\sigma_s^2+\sigma_\xi^2)$ be the slope that minimizes the test risk.
\begin{enumerate}
  \item For every $\gamma\in(0,1]$, the fitted slope satisfies $\beta(\gamma)>\beta(0)=\beta^\star$, and the excess test risk is $R_{\mathrm{test}}(\gamma)-R_{\mathrm{test}}(0) = \gamma^2\sigma_e^4/(\sigma_s^2+\sigma_\xi^2) + O(\gamma^3)$.
  \item The gap $R_{\mathrm{test}}(\gamma)-R_{\mathrm{train}}(\gamma)$ is zero at $\gamma=0$ and positive for $\gamma>0$.
  \item The average of $M$ heads, of which $K$ are fitted on views with memorization level $\gamma$ and $M-K$ on otherwise identical views with $\gamma=0$, has excess test risk $(K/M)^2$ times that of item~1.
\end{enumerate}
\end{proposition}
\end{minipage}\par\medskip

The proof is given in Appendix~\ref{app:proof}. On the training rows, the embedding of a fine-tuned encoder contains part of the label's noise, so the head gives it a larger weight than is optimal for new rows (item~1). Item~2 justifies the probe gap as a measurement of memorization. Item~3 motivates MMView (Section~\ref{sec:mmview}): members that read views which have not seen the labels shrink the excess risk by $(K/M)^2$. Consistent with this, replacing half of the fine-tuned views with frozen ones removes more error on datasets with a larger probe gap (Figure~\ref{fig:memorization}b). The proposition assumes a linear head, and Section~\ref{sec:crossfit} confirms the effect for our in-context heads.

\begin{figure}[t]
  \centering
  \includegraphics[width=0.68\linewidth]{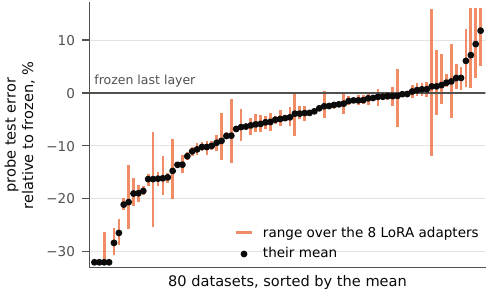}
  \caption{Test error of a linear probe on each of 8 LoRA adapters that differ only in their seed, relative to the same probe on the frozen last layer (small encoders, mean over 6 folds per dataset, with ranges clipped at the axis limits). On many datasets the spread among the 8 LoRA adapters is of the same size as the mean effect of fine-tuning.}
  \label{fig:variance}
\end{figure}

\paragraph{Fine-tuning is also high-variance.}
\label{sec:variance}
Figure~\ref{fig:variance} shows that the seed-to-seed variance of fine-tuning is comparable to its average gain. Across the 480 dataset folds, the median gap between the best and the worst of the 8 LoRA adapters is 3.0\% of their mean probe error, while this mean error improves over the frozen last layer by a median of 4.4\%. On 39\% of the folds, this seed-to-seed spread exceeds the mean fine-tuning gain itself. On 20\% of them, the best fine-tune beats the frozen layer while the worst loses to it. Thus, a single fine-tuned encoder is unreliable. On many splits, the random seed alone determines whether fine-tuning helps.

\paragraph{Why not cross-fit the encoder?} The standard remedy for fitting one model on rows that another model was trained on is cross-fitting: split the training rows into $C$ folds, fine-tune one encoder per fold, embed each fold with an encoder that did not see it, and embed the test rows with a further encoder trained on all of them \citep{wolpert1992stacked,breiman1996stacked,chernozhukov2018double}. Three things make this a poor fit for encoders. It needs $C+1$ fine-tuned encoders per dataset instead of one, each trained and stored separately. Each fold's encoder sees only $(C-1)/C$ of the rows, which exacerbates an already high variance. Above all, cross-fitting was designed for predictions, which are scalars in a shared label space, so the fold predictions can simply be concatenated. Embeddings have no shared space, and two encoders fine-tuned from the same checkpoint, with the same recipe, on different halves of one dataset place the same row in different positions \citep{mehrer2020individual}. A cross-fitted context is therefore a patchwork of $C$ embedding spaces, with the test rows in a further one. Section~\ref{sec:crossfit} measures this and finds cross-fitting tied with the frozen (not fine-tuned) baseline.

\subsection{MMView}
\label{sec:mmview}

\begin{figure}[t]
  \centering
  \includegraphics[width=\linewidth]{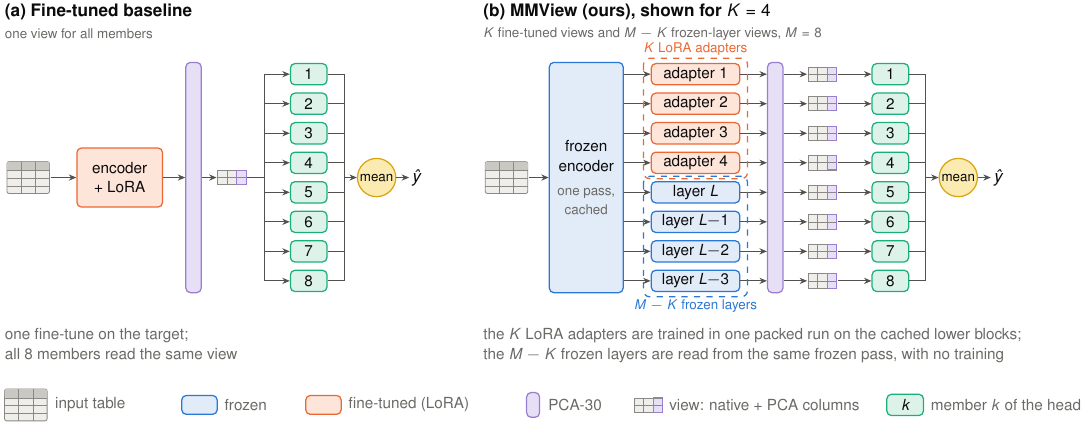}
  \caption{MMView next to the fine-tuned baseline. (a) The fine-tuned baseline gives the same view to all members of the head. (b) MMView with budget $K$ gives $K$ members a view from their own LoRA adapter, all trained in a single packed run, and the other $M-K$ members a view from a frozen layer of the same encoder, counting down from the last layer $L$ (images use the last 2 layers only). The figure shows $K=4$ of $M=8$. $K=0$ is frozen multiview and $K=M$ is fine-tuned multiview.}
  \label{fig:overview}
\end{figure}

MMView addresses both memorization and variance without cross-fitting. It uses the fact that tabular foundation models are already ensembles, so each member can read a different embedding of the same row. Some members read separately fine-tuned LoRA adapters, and averaging over them reduces the seed variance. The other members read frozen layers of the encoder, which have never seen the labels and therefore anchor the head against memorization. The size of the head does not change (Figure~\ref{fig:overview}).

\paragraph{View assignment.} MMView builds $M=8$ views and has one parameter, the fine-tuning budget $K\in\{0,\dots,M\}$. View $v<K$ reads LoRA adapter $v$, which is the baseline fine-tune with a different seed. View $v\ge K$ is a frozen view that reads layer $L-(v-K)$ of the unmodified encoder, counting from the last layer $L$ downward. For example, $K=0$ uses no fine-tuning and costs one forward pass of the frozen encoder with intermediate outputs kept (\emph{frozen multiview}). On the other hand, $K=M$ gives every member its own LoRA adapter (\emph{fine-tuned multiview}), which addresses the variance of Section~\ref{sec:variance} alone. Intermediate $K$ addresses both problems, and we use $K=4$ throughout unless stated otherwise.  We use the last 8 layers for text and the last 2 for images, cycling when a view requests a deeper layer. Which $K$ of the 8 positions receive fine-tuned views does not matter in practice (Section~\ref{sec:kcurve}).

\paragraph{Heads.} We apply MMView to three modern tabular foundation models: TabPFN-3.5 \citep{tabpfn35}, TabICLv2 \citep{tabiclv2}, and Kumo-Tabular \citep{kumotabular2026}, preserving each head's default ensemble size (8 members for TabPFN-3.5 and TabICLv2, 16 for Kumo-Tabular), member configurations, and native aggregation rule. Each view has its own PCA, and ensemble member $m$ is assigned cyclically to view $m \bmod M$ ($M=8$). Implementation details are in Appendix~\ref{app:hp}.

\begin{figure}[t]
  \centering
  \includegraphics[width=0.85\linewidth]{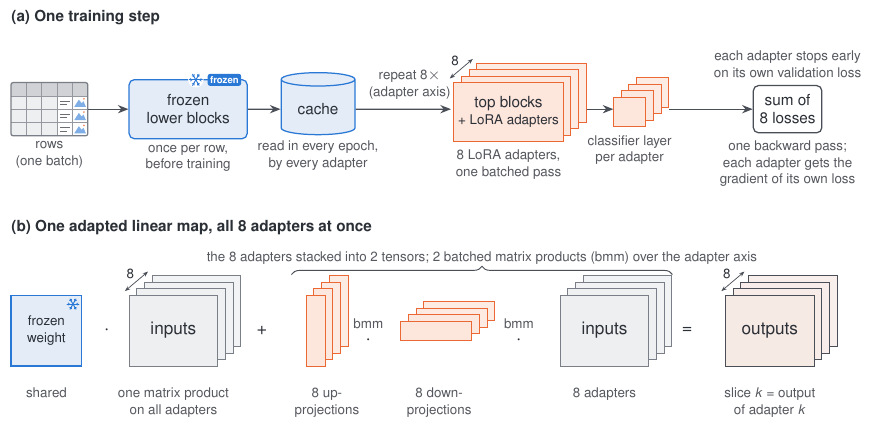}
  \caption{Cached packed LoRA. (a) The frozen lower blocks run once per input and their output is cached. Each training step runs the tuned top blocks for all 8 LoRA adapters in one batched pass, and one backward pass of the summed loss trains them all. (b) In each tuned linear map, the shared frozen weight multiplies the inputs of all adapters in one product, and two batched products give the 8 low-rank updates.}
  \label{fig:packed}
\end{figure}

\paragraph{Cached packed LoRA.} Training $K$ LoRA adapters separately would cost $K$ fine-tunes. We train all $M=8$ in one run (Figure~\ref{fig:packed}). The low-rank factors of the 8 adapters and their 8 classifier layers are stacked along a new axis. In each tuned linear map the frozen weight is applied once to the inputs, and the two batched matrix products add the 8 low-rank updates. The adapters share no trainable parameters, so one backward pass of the summed loss gives each adapter its own gradient. Each adapter also keeps its own gradient clipping, early stopping, and best-epoch weights. Because LoRA is applied to the last 3 blocks only, the output of the blocks below is identical for every adapter and every epoch. We compute it once per distinct input, in evaluation mode, and every training, validation and embedding step reads it from a cache. In recorded GPU time per training row, a packed run of $K=8$ adapters takes 1.9 times as long as one published fine-tune with the small encoders and 0.54 times as long with the large ones (Appendix~\ref{app:cost}).

\section{Experimental setup}
\label{sec:setup}

\begin{table}[b]
  \centering
  \caption{The 80 MulTaBench datasets by main modality and task, with the number of training rows per split.}
  \label{tab:datasets}
  \small
  \begin{tabular}{lccccc}
    \toprule
     & \multicolumn{3}{c}{datasets} & \multicolumn{2}{c}{training rows} \\
    \cmidrule(lr){2-4}\cmidrule(lr){5-6}
    modality & bin. & multi. & regr. & median & range \\
    \midrule
    image & 5 & 15 & 20 & 6,277 & 267--10,000 \\
    text & 6 & 14 & 20 & 9,797 & 533--10,000 \\
    \midrule
    all & 11 & 29 & 40 & 8,273 & 267--10,000 \\
    \bottomrule
  \end{tabular}
\end{table}

\paragraph{Benchmark.} We use MulTaBench \citep{multabench2026} with its leaderboard protocol and code. The benchmark has 80 datasets, each with native numeric, categorical or datetime columns and at least one image or text column (Table~\ref{tab:datasets}). They come in two sets of 40: a \emph{core} set, on which fine-tuning the encoder on the target improves over frozen embeddings, and an \emph{extended} set, on which it does not. Each set has 20 datasets whose main modality is an image column and 20 whose main modality is text. We report all 80 together and each set separately. Every dataset is evaluated on 6 splits (3-fold cross-validation repeated twice). The error is $1-$ROC-AUC for binary classification, log-loss for multiclass classification, and RMSE for regression.

\begin{figure}[t]
  \centering
  \includegraphics[width=\linewidth]{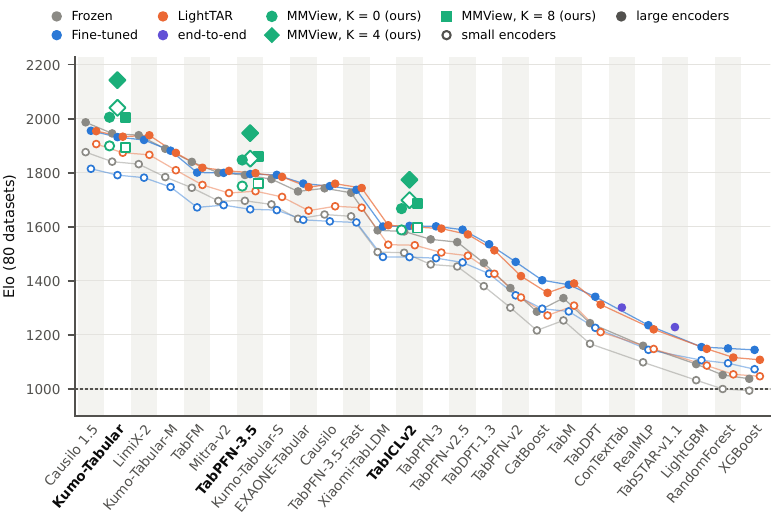}
  \caption{The MulTaBench leaderboard on all 80 datasets with our entries added: Elo of each of the 26 tabular models with every encoding it is entered with, 164 entries rated jointly. Models are ordered by their best published entry, and the three heads we use are in bold. Hollow markers are the small encoders and filled markers the large ones. For each head and encoder size, MMView with $K=4$ is above every published encoding of that head, and Kumo-Tabular with $K=4$ and the large encoders is the highest-rated entry. The dashed line is the anchor, RandomForest with frozen small embeddings. Intervals and ranks are given in Appendix~\ref{app:boards}.}
  \label{fig:board}
\end{figure}

\paragraph{Encoders and views.} Text is embedded with E5 \citep{e5} and images with DINOv3 \citep{dinov3}. \emph{Small} refers to E5-small-v2 with DINOv3 ViT-S/16, both with 12 blocks, and \emph{large} to E5-large-v2 with DINOv3 ViT-L/16, both with 24 layers. Following the MulTaBench protocol, each text column is embedded separately as ``column: value'' and reduced via a per-column 30-component PCA fitted on the training rows. We keep the number of components fixed. Frozen text views read the last 8 layers (5--12 small, 17--24 large) and frozen image views the last 2. The LoRA recipe is that of the fine-tuned baseline and is given in Appendix~\ref{app:hp}.

\paragraph{Heads and baselines.} We wrap three tabular foundation models: TabICLv2 \citep{tabiclv2}, TabPFN-3.5 \citep{tabpfn35} and Kumo-Tabular \citep{kumotabular2026}, with default hyperparameters. For each head and encoder size we run $K\in\{0,4,8\}$, and with the small encoders every $K$ from 0 to 8. The baselines are the 146 entries of the MulTaBench leaderboard (Figure~\ref{fig:board}), covering 26 tabular models (including the three heads themselves), most entered with frozen, fine-tuned, and LightTAR embeddings at both encoder sizes. LightTAR does not fine-tune the encoder: it appends to the PCA of the frozen embeddings a few target-aware features, extracted with regularized partial least squares (PLS) from the final and an intermediate encoder layer \citep{lighttar2026}.

\paragraph{Statistics.} Elo ratings follow the MulTaBench leaderboard protocol with 95\% bootstrap confidence intervals over datasets (Appendix~\ref{app:boards}), rating our 18 entries jointly with the 146 published ones (164 total). For paired comparisons a dataset counts once, with its error averaged over the 6 folds. We also report the median relative difference in error across datasets, with $^{*}$ marking a two-sided Wilcoxon signed-rank test at $p<0.05$.

\paragraph{Compute.} Following the MulTaBench leaderboard protocol, we measure cost as GPU seconds per 1,000 rows, summing encoding, fine-tuning (where used), head fit, and prediction. The full cost of a pack of 8 LoRA adapters is charged to every $K>0$, even though $K=4$ uses only half of them. We estimate the complete study (960 packed fine-tunes, 15,840 head runs, and the cross-fitting experiment) at roughly 650 GPU hours, about half of it for packed fine-tuning.

\section{Results}
\label{sec:results}

\begin{table}[t]
  \centering
  \caption{Head-to-head comparisons on 80 datasets: W--L, with the median relative difference in error in percent in parentheses (negative favors the first system). The upper block compares MMView with $K=4$ against the published entries of the same head and encoder size. $^{*}$: Wilcoxon $p<0.05$.}
  \label{tab:h2h}
  \small
  \input{figures/tab_headtohead.tex}
\end{table}

\paragraph{A new best entry.} Kumo-Tabular with MMView at $K=4$ and the large encoders has the highest Elo of the 164 entries, 2144 [2073, 2226] (Figure~\ref{fig:board}). The best published entry, Causilo~1.5 \citep{causilo15} with frozen large embeddings, is at 1987 [1922, 2069]. The best published encoding of Kumo-Tabular itself is at 1946. Kumo-Tabular with MMView at $K=4$ and the small encoders is second at 2041, above every published entry that uses the large encoders. This lead holds across subsets: the large-encoder entry ranks first on the core, extended, and image sets, and second on the text set behind a text-only method (Appendix~\ref{app:boards}).

\paragraph{Uniform gains for every head.} For all three heads and both encoder sizes, $K=4$ beats the head's frozen, fine-tuned and LightTAR entries (Figure~\ref{fig:board}, Table~\ref{tab:h2h}), with between 63 and 78 wins on 80 datasets and a median error 1.1--3.4\% lower. The gain in Elo over the head's best published encoding of the same size is 121 to 198 points. TabICLv2 gains the most (2.3--3.4\% lower median error). MMView with small encoders even surpasses larger encoders without it: $K=4$ on the small encoders is rated above every published large-encoder entry (frozen, fine-tuned, and LightTAR) of the same head.

\paragraph{Mixing fine-tuned and frozen views is essential.} Across all six head--encoder combinations (Table~\ref{tab:h2h}), the $K=4$ mix beats both pure variants: it wins on 57--63 of 80 datasets against frozen multiview ($K=0$) and on 62--70 against fine-tuned multiview ($K=8$). The two pure variants are indistinguishable from each other (34--38 wins for $K=8$, $p\ge0.2$), although $K=8$ does beat the fine-tuned baseline (69--76 wins). Averaging away the seed variance of Section~\ref{sec:variance} therefore helps, but is not sufficient on its own.

\paragraph{Frozen multiview against a fine-tune.} Frozen multiview ($K=0$) beats the single fine-tuned entry on 50--58 of 80 datasets in all six settings (Table~\ref{tab:h2h}), with 0.6--1.6\% lower median error and a rating 52 to 108 Elo points higher. It does so at 6--17\% of the cost of a single fine-tune (Appendix~\ref{app:cost}). Kumo-Tabular with $K=0$ and the large encoders ranks third overall and extends the cost--accuracy front (Figure~\ref{fig:pareto}).

\section{Ablations}
\label{sec:ablations}

\subsection{The fine-tuning budget $K$}
\label{sec:kcurve}

\begin{figure}[t]
  \centering
  \includegraphics[width=0.68\linewidth]{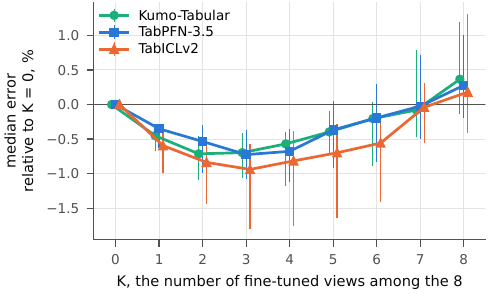}
  \caption{Median over 80 datasets of the error at each $K$ relative to $K=0$, with 95\% bootstrap intervals (small encoders, all 9 values measured). The error is lowest between $K=2$ and $K=4$ and returns to the level of $K=0$ at $K=7$.}
  \label{fig:kcurve}
\end{figure}

With the small encoders we evaluate every $K$ from 0 to 8 for all three heads (Figure~\ref{fig:kcurve}). The curve has the same U-shape for each head: the error falls as the first fine-tuned views replace the deepest frozen layers, reaches a flat minimum across $K\in\{2,3,4\}$, and rises again until $K=8$ is slightly worse than $K=0$. This shape matches the story of Section~\ref{sec:memorization}. Each fine-tuned view adds more signal than the frozen layer it replaces (and averaging several reduces seed noise), but it also increases the memorization bias that fine-tuned views share.

The gain of the mix over $K=8$ also fits the usual picture of ensembles, which gain when their members make different errors \citep{krogh1995neural}: frozen views err differently from fine-tuned views. On classification datasets, a single frozen view correctly classifies 21--28\% of the test rows that all 8 fine-tuned views misclassify (median over dataset folds). Section~\ref{sec:crossfit} shows that this difference matters because of memorization. Finally, the result does not depend on which members read fine-tuned views. Because each run stores per-member predictions, we can evaluate all 70 assignments of 4 fine-tuned views to 8 positions without new runs. Our default assignment beats a median of 46\% (TabICLv2) and 53\% (TabPFN-3.5) of the alternatives.

\subsection{Memorization and cross-fitting}
\label{sec:crossfit}

We now test the memorization account of Section~\ref{sec:memorization} and out-of-fold cross-fitting directly (Table~\ref{tab:crossfit}).

\begin{table}[tb]
  \centering
  \caption{Cross-fitting experiment (fold 0, small encoders): W--L over 80 datasets, with the median relative difference in error in percent in parentheses (negative favors the first system). In the upper block the head reads one half of the training rows, and its fine-tuned views are \emph{seen} if they were tuned on that half and \emph{unseen} if they were tuned on the other. In the lower block the head reads all training rows. \emph{Cross-fitted}: each half is embedded by the pack tuned on the other half. \emph{One half's pack}: a single pack tuned on one half embeds all rows. The other arms are the standard runs. $^{*}$: Wilcoxon $p<0.05$.}
  \label{tab:crossfit}
  \small
  \input{figures/tab_crossfit.tex}
\end{table}

\paragraph{Setup.} On fold 0 of each dataset, we split the training rows into two stratified halves and fine-tune one pack of 8 LoRA adapters on each, i.e., 16 in total. We first give the head one half as context. We call its fine-tuned views \emph{seen} if they come from the pack tuned on the same half, and \emph{unseen} if they come from the other half's pack. We then give the head all training rows and \emph{cross-fit} them: each half is embedded by the other half's pack. For the test rows we use one of the two packs, rather than the further encoder trained on all training rows that the standard protocol prescribes. As we show below, this choice favors cross-fitting.

\paragraph{Memorization causes the damage.} With $K=8$, seen fine-tuned views lose to unseen ones on 63--68 of 80 datasets, with 1.3--1.7\% higher median error (Table~\ref{tab:crossfit}). Relative to frozen multiview on the same context, unseen views win on 53--55 of 80 datasets and lower the median error by 0.6--0.7\%, whereas seen views lose on 45--47 and raise it by 0.3--0.6\%. This illustrates that fine-tuning by itself is helpful. However, fitting the head on the rows the encoder was tuned on is actively harmful.

\paragraph{Frozen views counter it.} Replacing four fine-tuned views with frozen layers lowers the error by 0.8--1.3\% when the fine-tuned views are seen. With unseen views, $K=4$ stays slightly ahead of $K=8$ (0.1--0.2\%), which we attribute to less correlated predictions. Frozen views therefore help both by countering memorization and by increasing ensemble diversity. The main experiment supports the memorization effect: the gain of $K=4$ over $K=8$ grows with the probe gap of the dataset (Figure~\ref{fig:memorization}b).

\paragraph{Cross-fitting is not a better fix.} Relative to the standard $K=8$ pack, cross-fitting changes three things: it removes memorization, it tunes each pack on only half of the rows, and it splits the context across two embedding spaces, leaving a \emph{seam} between the halves. Compared to the default $K=8$, cross-fitting lowers the error by 0.3--0.5\%. To isolate the effect of the seam, we add a control that embeds all rows with the pack tuned on one half alone. The control sees the same amount of data, leaves its own half memorized, and keeps every row in one space, so it trades the seam for memorization on half of the rows. Cross-fitting is no better than this control: what it gains by removing memorization, it loses to the seam. Cross-fitting also ties frozen multiview, and MMView with $K=4$ beats it on 59--64 of 80 datasets with 0.7--1.5\% lower median error.

We also measure the seam directly. We fit a logistic regression that predicts, from a training row's embedding, which half the row belongs to. Under a single encoder the two halves are virtually indistinguishable (median AUC 0.504), whereas under cross-fitting they separate almost perfectly (0.919), although the two packs share the recipe and the seeds and differ only in their training half. The same seam reaches the test rows: they are indistinguishable from the half their own pack embedded (0.501) and separable from the other half (0.917).

The arm we ran is also cross-fitting's best case. If we fit a third encoder, then we would essentially introduce a second seam between train and test rows. Similarly, introducing more folds would introduce more seams, while simultaneously raising the computation and storage costs. Frozen views avoid the problem altogether: they have never seen the labels, they embed training and test rows in one space, and they cost a single forward pass.

\section{Limitations}
\label{sec:limitations}

Our study has several limitations. First, following the fine-tuned baseline of MulTaBench, we fine-tune only each dataset's main modality and place LoRA adapters in the last three transformer blocks (which enables prefix caching). For the sake of ablations, we always fine-tune $K=8$ LoRA adapters per dataset. Hence, the times we provide for MMView with $K < 8$ are the worst case. Our cross-fitting arm embeds the test rows with one of the two packs rather than with a third encoder trained on all training rows. This favors cross-fitting on the train--test mismatch we measure, but a third encoder would also see twice as many rows as either pack. In addition, MMView relies on the built-in ensembles of tabular foundation models, whereas a non-ensemble head (such as a single gradient-boosted tree) would require multiple separate fits. Finally, MulTaBench uses random train--test splits, so we do not evaluate temporal or grouped shifts.

\section{Conclusion}
\label{sec:conclusion}

Fine-tuning a pretrained encoder on the same rows used to fit a downstream tabular head makes the encoder memorize training labels, which shifts embedding quality between train and test, and its outcome varies strongly with the seed. MMView addresses both within the native ensemble of a tabular foundation model, by giving some members separately fine-tuned LoRA adapters and the rest frozen encoder layers. On the 80 MulTaBench datasets it sets a new state of the art, and beats the fine-tuned baseline even without fine-tuning. The memorization we measure is not particular to LoRA or to these encoders, and we expect it wherever a representation is fine-tuned on the rows that a downstream learner consumes.

\section*{AI Use Statement}

We used a large language model as a coding and writing assistant: it helped write analysis and plotting scripts, check numbers in the text against the result files, and draft and edit text. The authors designed the method and the experiments and take full responsibility for the content.

\bibliography{references}
\bibliographystyle{unsrtnat}

\clearpage
\appendix

\section{Hyperparameters and implementation details}
\label{app:hp}

\paragraph{Encoders.} Text: E5-small-v2 or E5-large-v2. A cell becomes the string ``passage: column: value'', truncated to 512 tokens, and its embedding is the L2-normalized masked mean over tokens. Images: DINOv3 ViT-S/16 or ViT-L/16. The embedding is the CLS token after the final normalization layer. Frozen layer views pool the hidden state of an intermediate layer in the same way. MulTaBench labels each dataset with its main modality, and the encoder of that modality is the one fine-tuned. On image datasets, the text columns stay frozen. Each column's embeddings are standardized and reduced to 30 principal components fitted on the training rows of the split, separately per view.

\paragraph{Fine-tuning.} Table~\ref{tab:hp-ft} lists the recipe, which is that of the fine-tuned baseline, without change. Each LoRA adapter has a linear classification layer on the pooled output of the last block and is trained with cross-entropy. A regression target is first cut into 20 quantile bins. 10\% of the training rows (at most 1K, stratified) are held out for early stopping, and the weights of the best epoch are restored. Adapter $v$ uses seed $42+v$. All adapters of a pack see the same sequence of mini-batches.

\begin{table}[b]
  \centering
  \caption{Fine-tuning recipe (that of the fine-tuned baseline), used for every LoRA adapter.}
  \label{tab:hp-ft}
  \small
  \begin{tabular}{lcc}
    \toprule
     & E5 (text) & DINOv3 (image) \\
    \midrule
    tuned blocks & \multicolumn{2}{c}{last 3 (10--12 of 12, or 22--24 of 24)} \\
    tuned linear maps & \multicolumn{2}{c}{attention (query, key, value, output) and both MLP layers} \\
    LoRA rank / alpha / dropout & \multicolumn{2}{c}{16 / 32 / 0.1} \\
    learning rate & $10^{-4}$ & $10^{-3}$ \\
    maximum epochs & 50 & 100 \\
    optimizer & \multicolumn{2}{c}{AdamW, weight decay $10^{-3}$, linear decay to 0, no warmup} \\
    batch size / gradient clipping & \multicolumn{2}{c}{256 / 1.0 (per adapter)} \\
    early stopping & \multicolumn{2}{c}{patience 3 epochs on the validation loss (per adapter)} \\
    \bottomrule
  \end{tabular}
\end{table}

\paragraph{Cached packed LoRA.} The cache holds the output of the frozen blocks below the tuned ones for every distinct input of the fold's training and test rows, computed once in evaluation mode. Test rows pass only through this label-free step and the final embedding step. Training and validation read training rows only. Text is stored without padding and padded per batch. When the 8 adapters do not fit in GPU memory for a batch of long texts, they are processed in chunks of adapters. Matrix products use TF32.

\paragraph{Heads.} TabICLv2 (\texttt{tabicl} 2.0.3, 8 members), TabPFN-3.5 (\texttt{tabpfn} 9.2.0, 8 members), and Kumo-Tabular (16 members) are used with default settings and default ensemble sizes, with member $m$ reading view $m \bmod M$ ($M=8$) and each view having its own PCA. Kumo-Tabular natively takes one table per member. TabPFN-3.5 is fitted once per view: each fit constructs the complete default ensemble (configurations, seeds, feature subsets) and keeps only the estimators assigned to its view, and the predictions of all estimators are averaged as TabPFN does. TabICLv2 partitions its default 8 members (the product of feature shuffles and normalizations) across the views and pools them by its own rule: member logits are averaged before a softmax at temperature 0.9 (equivalently, the renormalized weighted geometric mean of class probabilities), while regression outputs are averaged. With 8 identical views each wrapper reproduces the unmodified model (to $10^{-5}$ for TabICLv2), so any difference from the published entries comes solely from the views. Each run had 8 CPU cores and 32\,GB of memory, as the leaderboard requires.

\clearpage
\section{Ratings on the five boards}
\label{app:boards}

Elo follows the leaderboard's Bradley--Terry fit with one battle per pair of entries on every dataset fold, anchored at 1000 on RandomForest with frozen small embeddings, with 95\% intervals from 1,000 bootstrap resamples of the datasets. Table~\ref{tab:board} lists the 10 highest-rated entries on all 80 datasets with their 95\% bootstrap intervals, and Table~\ref{tab:boards} gives the Elo and rank of every MMView entry on all 80 datasets, on the core and extended sets, and on the image and text datasets. Each board is rated separately with all entries that have runs on it. The text board has 236 entries because text-only interfaces are also entered there.

\begin{table}[!h]
  \centering
  \caption{The 10 highest-rated of 164 entries on all 80 datasets. Ours in bold.}
  \label{tab:board}
  \small
  \input{figures/tab_board.tex}
\end{table}

\begin{table}[!h]
  \centering
  \caption{Elo and rank (in parentheses) of the MMView entries on five boards. The number of entries per board is in the header. Bold: first place.}
  \label{tab:boards}
  \small
  \setlength{\tabcolsep}{4.5pt}
  \input{figures/tab_boards_ours.tex}
\end{table}

\clearpage
\section{Cost}
\label{app:cost}

Table~\ref{tab:cost} gives the components of the cost of the entries of the three heads in GPU seconds per 1,000 rows. There are a few small caveats here that are worth highlighting. First, the fit time of an MMView head contains eight PCA fits. With the large encoders, the cache is read from from the disk. Finally, the full $K=8$ cost is charged to $K=4$ in full, although it uses half of the LoRA adapters. With these choices, frozen multiview costs 1.4 to 2.4 times the single frozen encoding and 6--17\% of the fine-tuned baseline. MMView with $K=4$ costs twice the fine-tuned baseline with the small encoders and 59--62\% of it with the large ones.

\begin{table}[!h]
  \centering
  \caption{Cost components in GPU seconds per 1,000 rows as recorded, without conversion between GPU types (mean over datasets for encoding and fine-tuning, median over runs for fit and prediction).}
  \label{tab:cost}
  \small
  \input{figures/tab_cost.tex}
\end{table}

\section{Proof of Proposition~\ref{prop:mem}}
\label{app:proof}

Write $a=\sigma_s^2$, $b=\sigma_e^2$ and $c=\sigma_\xi^2$.

\emph{Item 1.} The least-squares slope on the training rows is $\beta(\gamma)=\mathrm{Cov}(y,\tilde z)/\mathrm{Var}(\tilde z) = (a+\gamma b)/(a+\gamma^2 b+c)$. On a new row, a predictor $\beta z$ has risk $\mathbb{E}(y-\beta z)^2 = b + (1-\beta)^2a + \beta^2c$, a quadratic in $\beta$ with second derivative $2(a+c)$ and minimizer $\beta^\star=a/(a+c)=\beta(0)$. Moreover,
\begin{equation*}
  \beta(\gamma)-\beta^\star = \frac{\gamma b\,[(a+c)-\gamma a]}{(a+c)(a+\gamma^2b+c)} > 0 \quad\text{for } \gamma\in(0,1],
\end{equation*}
because $(a+c)-\gamma a\ge c>0$. Since the test risk is quadratic in $\beta$ with minimizer $\beta^\star$, $R_{\mathrm{test}}(\gamma)-R_{\mathrm{test}}(0)=(\beta(\gamma)-\beta^\star)^2(a+c)$. The display above gives $\beta(\gamma)-\beta^\star=\gamma b/(a+c)+O(\gamma^2)$, hence the expansion.

\emph{Item 2.} The residual variance of the regression on the training rows is $R_{\mathrm{train}}(\gamma)=a+b-(a+\gamma b)^2/(a+\gamma^2b+c)$, and
\begin{equation*}
  \frac{d}{d\gamma}\,\frac{(a+\gamma b)^2}{a+\gamma^2b+c} = \frac{2b\,(a+\gamma b)\,[a(1-\gamma)+c]}{(a+\gamma^2b+c)^2} > 0 \quad\text{on } [0,1].
\end{equation*}
At $\gamma=0$ training and new rows have the same distribution, so $R_{\mathrm{train}}(0)=R_{\mathrm{test}}(0)$, and for $\gamma>0$ we have $R_{\mathrm{test}}(\gamma)\ge R_{\mathrm{test}}(0)=R_{\mathrm{train}}(0)>R_{\mathrm{train}}(\gamma)$.

\emph{Item 3.} On a new row all views equal $z$, so the average of the $M$ heads is $\bar\beta z$ with $\bar\beta=\beta^\star+(K/M)(\beta(\gamma)-\beta^\star)$, and the identity of item~1 gives the excess risk $(K/M)^2(\beta(\gamma)-\beta^\star)^2(a+c)$.

\emph{Native column.} Let $x=s+\eta$ with $\eta$ of variance $h>0$, independent of the other variables, and let the head regress $y$ on $(\tilde z,x)$. The normal equations give the weight of $x$ as
\begin{equation*}
  w_x(\gamma)=\frac{a\,[c-\gamma(1-\gamma)b]}{D(\gamma)},\qquad D(\gamma)=(a+\gamma^2b+c)(a+h)-a^2>0 .
\end{equation*}
The numerator is at most $ac$, its value at $\gamma=0$, and $D$ is strictly increasing in $\gamma$, so $w_x(\gamma)<w_x(0)$ for every $\gamma\in(0,1]$.

\end{document}

%% file: figures/tab_headtohead.tex
\begin{tabular}{llccc}
\toprule
\multicolumn{5}{l}{\emph{MMView with $K=4$ against the published encodings of the same head}} \\
\addlinespace[2pt]
head & enc. & vs.\ Frozen & vs.\ Fine-tuned & vs.\ LightTAR \\
\midrule
Kumo-Tabular & S & 67--13$^{*}$ ($-$1.8) & 75--5$^{*}$ ($-$2.2) & 66--14$^{*}$ ($-$1.6) \\
 & L & 69--11$^{*}$ ($-$1.7) & 78--2$^{*}$ ($-$1.8) & 64--16$^{*}$ ($-$1.6) \\
TabPFN-3.5 & S & 67--13$^{*}$ ($-$1.9) & 74--6$^{*}$ ($-$3.0) & 63--17$^{*}$ ($-$1.1) \\
 & L & 67--13$^{*}$ ($-$1.9) & 74--6$^{*}$ ($-$1.8) & 68--12$^{*}$ ($-$1.4) \\
TabICLv2 & S & 72--8$^{*}$ ($-$2.6) & 76--4$^{*}$ ($-$3.4) & 69--11$^{*}$ ($-$2.4) \\
 & L & 73--7$^{*}$ ($-$2.9) & 75--5$^{*}$ ($-$2.3) & 67--13$^{*}$ ($-$2.4) \\
\midrule
\multicolumn{5}{l}{\emph{MMView variants against each other and the fine-tuned baseline}} \\
\addlinespace[2pt]
head & enc. & $K=4$ vs.\ $K=0$ & $K=4$ vs.\ $K=8$ & $K=0$ vs.\ Fine-tuned \\
\midrule
Kumo-Tabular & S & 60--20$^{*}$ ($-$0.6) & 69--11$^{*}$ ($-$1.4) & 54--26$^{*}$ ($-$1.1) \\
 & L & 58--22$^{*}$ ($-$0.5) & 67--13$^{*}$ ($-$0.8) & 50--30$^{*}$ ($-$0.6) \\
TabPFN-3.5 & S & 57--23$^{*}$ ($-$0.7) & 70--10$^{*}$ ($-$1.0) & 58--22$^{*}$ ($-$1.3) \\
 & L & 61--19$^{*}$ ($-$0.5) & 62--18$^{*}$ ($-$0.8) & 55--25$^{*}$ ($-$0.8) \\
TabICLv2 & S & 61--19$^{*}$ ($-$0.8) & 70--10$^{*}$ ($-$1.2) & 58--22$^{*}$ ($-$1.6) \\
 & L & 63--17$^{*}$ ($-$0.8) & 64--16$^{*}$ ($-$0.9) & 54--26$^{*}$ ($-$0.8) \\
\bottomrule
\end{tabular}

%% file: figures/tab_crossfit.tex
\begin{tabular}{lccc}
\toprule
comparison & Kumo-Tabular & TabPFN-3.5 & TabICLv2 \\
\midrule
\multicolumn{4}{l}{\emph{context: one half of the training rows}} \\
\addlinespace[3pt]
$K=8$ unseen vs.\ frozen, $K=0$ & 54--26$^{*}$ ($-$0.7) & 53--27$^{*}$ ($-$0.7) & 55--25$^{*}$ ($-$0.6) \\
\quad{\footnotesize\itshape fine-tuning without memorization} & & & \\
\addlinespace[3pt]
$K=8$ seen vs.\ frozen, $K=0$ & 33--47 ($+$0.5) & 35--45 ($+$0.3) & 33--47 ($+$0.6) \\
\quad{\footnotesize\itshape fine-tuning with memorization} & & & \\
\addlinespace[3pt]
$K=8$ seen vs.\ $K=8$ unseen & 12--68$^{*}$ ($+$1.4) & 17--63$^{*}$ ($+$1.3) & 13--67$^{*}$ ($+$1.7) \\
\quad{\footnotesize\itshape cost of memorization} & & & \\
\addlinespace[3pt]
$K=4$ seen vs.\ $K=8$ seen & 64--16$^{*}$ ($-$0.8) & 59--21$^{*}$ ($-$1.0) & 68--12$^{*}$ ($-$1.3) \\
\quad{\footnotesize\itshape frozen views, with memorization} & & & \\
\addlinespace[3pt]
$K=4$ unseen vs.\ $K=8$ unseen & 46--34 ($-$0.2) & 41--39 ($-$0.1) & 44--36 ($-$0.1) \\
\quad{\footnotesize\itshape frozen views, no memorization} & & & \\
\addlinespace[3pt]
$K=4$ seen vs.\ $K=8$ unseen & 30--50$^{*}$ ($+$0.2) & 29--51$^{*}$ ($+$0.2) & 33--47 ($+$0.1) \\
\quad{\footnotesize\itshape mix vs.\ unseen fine-tuned views} & & & \\
\midrule
\multicolumn{4}{l}{\emph{context: all training rows}} \\
\addlinespace[3pt]
cross-fitted $K=8$ vs.\ standard $K=8$ & 45--35 ($-$0.5) & 46--34 ($-$0.3) & 50--30$^{*}$ ($-$0.4) \\
\quad{\footnotesize\itshape what cross-fitting removes} & & & \\
\addlinespace[3pt]
cross-fitted $K=8$ vs.\ one half's pack & 34--46$^{*}$ ($+$0.1) & 36--44 ($+$0.1) & 36--44 ($+$0.1) \\
\quad{\footnotesize\itshape cross-fitting vs.\ one embedding space} & & & \\
\addlinespace[3pt]
cross-fitted $K=8$ vs.\ frozen, $K=0$ & 44--36 ($-$0.1) & 39--41 ($+$0.1) & 42--38 ($-$0.0) \\
\quad{\footnotesize\itshape cross-fitting vs.\ no fine-tuning} & & & \\
\addlinespace[3pt]
MMView, $K=4$ vs.\ cross-fitted $K=8$ & 64--16$^{*}$ ($-$0.9) & 59--21$^{*}$ ($-$0.7) & 64--16$^{*}$ ($-$1.5) \\
\quad{\footnotesize\itshape mix vs.\ cross-fitting} & & & \\
\bottomrule
\end{tabular}

%% file: figures/tab_board.tex
\begin{tabular}{rlccc}
\toprule
 & entry & Elo [95\% CI] & win rate & avg.\ rank \\
\midrule
1 & \textbf{Kumo-Tabular (MMView K=4, L)} & 2144 [2073, 2226] & 0.927 & 12.9 \\
2 & \textbf{Kumo-Tabular (MMView K=4, S)} & 2041 [1998, 2096] & 0.881 & 20.4 \\
3 & \textbf{Kumo-Tabular (MMView K=0, L)} & 2006 [1935, 2085] & 0.862 & 23.6 \\
4 & \textbf{Kumo-Tabular (MMView K=8, L)} & 2005 [1948, 2069] & 0.861 & 23.7 \\
5 & Causilo 1.5 (Frozen, L) & 1987 [1922, 2069] & 0.850 & 25.4 \\
6 & Causilo 1.5 (Fine-tuned, L) & 1956 [1904, 2016] & 0.830 & 28.7 \\
7 & Causilo 1.5 (LightTAR, L) & 1955 [1877, 2048] & 0.829 & 28.9 \\
8 & \textbf{TabPFN-3.5 (MMView K=4, L)} & 1947 [1894, 2005] & 0.824 & 29.7 \\
9 & Kumo-Tabular (Frozen, L) & 1946 [1885, 2018] & 0.823 & 29.8 \\
10 & LimiX-2 (Frozen, L) & 1940 [1876, 2016] & 0.819 & 30.6 \\
\bottomrule
\end{tabular}

%% file: figures/tab_boards_ours.tex
\begin{tabular}{llcccccc}
\toprule
 head & enc. & $K$ & all 80 & core 40 & extended 40 & image & text \\
 & & & {\footnotesize 164 entries} & {\footnotesize 164 entries} & {\footnotesize 164 entries} & {\footnotesize 164 entries} & {\footnotesize 236 entries} \\
\midrule
Kumo-Tabular & S & 0 & 1900 (\#16) & 2109 (\#27) & 1833 (\#8) & 1877 (\#26) & 1875 (\#19) \\
 &  & 4 & 2041 (\#2) & 2317 (\#3) & 1908 (\#4) & 2034 (\#2) & 1957 (\#7) \\
 &  & 8 & 1894 (\#17) & 2181 (\#15) & 1745 (\#24) & 1856 (\#30) & 1873 (\#20) \\
 & L & 0 & 2006 (\#3) & 2241 (\#10) & 1915 (\#3) & 2001 (\#5) & 1940 (\#8) \\
 &  & 4 & \textbf{2144 (\#1)} & \textbf{2459 (\#1)} & \textbf{1982 (\#1)} & \textbf{2132 (\#1)} & 2029 (\#2) \\
 &  & 8 & 2005 (\#4) & 2333 (\#2) & 1830 (\#10) & 1949 (\#10) & 1979 (\#5) \\
\midrule
TabPFN-3.5 & S & 0 & 1751 (\#51) & 1967 (\#59) & 1665 (\#38) & 1767 (\#54) & 1704 (\#67) \\
 &  & 4 & 1853 (\#25) & 2133 (\#22) & 1709 (\#31) & 1899 (\#16) & 1756 (\#55) \\
 &  & 8 & 1760 (\#48) & 2066 (\#36) & 1588 (\#63) & 1794 (\#43) & 1688 (\#75) \\
 & L & 0 & 1848 (\#26) & 2092 (\#31) & 1738 (\#26) & 1892 (\#18) & 1759 (\#53) \\
 &  & 4 & 1947 (\#8) & 2268 (\#5) & 1774 (\#16) & 2008 (\#4) & 1821 (\#36) \\
 &  & 8 & 1861 (\#24) & 2212 (\#12) & 1659 (\#41) & 1891 (\#20) & 1772 (\#49) \\
\midrule
TabICLv2 & S & 0 & 1589 (\#91) & 1794 (\#96) & 1503 (\#80) & 1633 (\#88) & 1536 (\#126) \\
 &  & 4 & 1699 (\#64) & 1982 (\#57) & 1545 (\#74) & 1760 (\#56) & 1610 (\#110) \\
 &  & 8 & 1597 (\#88) & 1894 (\#78) & 1424 (\#92) & 1621 (\#92) & 1553 (\#120) \\
 & L & 0 & 1668 (\#73) & 1913 (\#75) & 1549 (\#72) & 1730 (\#67) & 1584 (\#115) \\
 &  & 4 & 1775 (\#46) & 2089 (\#33) & 1597 (\#60) & 1850 (\#31) & 1659 (\#87) \\
 &  & 8 & 1687 (\#67) & 2023 (\#48) & 1484 (\#83) & 1712 (\#69) & 1625 (\#105) \\
\bottomrule
\end{tabular}

%% file: figures/tab_cost.tex
\begin{tabular}{llrrrrr}
\toprule
head & encoding & encode & fine-tune & fit & predict & total \\
\midrule
Kumo-Tabular & Frozen, S & 7.5 & 0 & 0.8 & 0.4 & 9 \\
 & Fine-tuned, S & 7.5 & 102 & 0.8 & 0.4 & 110 \\
 & MMView $K$=0, S & 14.4 & 0 & 2.7 & 1.0 & 18 \\
 & MMView $K$=4, S & 14.4 & 198 & 2.9 & 1.0 & 216 \\
 & MMView $K$=8, S & 14.4 & 198 & 2.9 & 0.8 & 216 \\
 & Frozen, L & 15.4 & 0 & 1.1 & 0.4 & 17 \\
 & Fine-tuned, L & 11.3 & 378 & 1.3 & 0.4 & 391 \\
 & MMView $K$=0, L & 18.3 & 0 & 5.4 & 0.7 & 24 \\
 & MMView $K$=4, L & 18.3 & 205 & 5.1 & 0.7 & 229 \\
 & MMView $K$=8, L & 18.3 & 205 & 5.1 & 0.7 & 229 \\
\midrule
TabPFN-3.5 & Frozen, S & 7.5 & 0 & 0.3 & 0.9 & 9 \\
 & Fine-tuned, S & 7.5 & 102 & 0.2 & 0.9 & 110 \\
 & MMView $K$=0, S & 14.4 & 0 & 2.4 & 2.1 & 19 \\
 & MMView $K$=4, S & 14.4 & 198 & 2.8 & 2.1 & 217 \\
 & MMView $K$=8, S & 14.4 & 198 & 2.9 & 2.3 & 217 \\
 & Frozen, L & 15.4 & 0 & 0.5 & 0.9 & 17 \\
 & Fine-tuned, L & 11.3 & 378 & 0.6 & 1.0 & 391 \\
 & MMView $K$=0, L & 18.3 & 0 & 14.5 & 1.9 & 35 \\
 & MMView $K$=4, L & 18.3 & 205 & 15.4 & 1.9 & 240 \\
 & MMView $K$=8, L & 18.3 & 205 & 13.2 & 1.9 & 238 \\
\midrule
TabICLv2 & Frozen, S & 7.5 & 0 & 0.3 & 0.5 & 8 \\
 & Fine-tuned, S & 7.5 & 102 & 0.3 & 0.5 & 110 \\
 & MMView $K$=0, S & 14.4 & 0 & 2.3 & 2.0 & 19 \\
 & MMView $K$=4, S & 14.4 & 198 & 2.4 & 1.9 & 216 \\
 & MMView $K$=8, S & 14.4 & 198 & 2.3 & 2.0 & 216 \\
 & Frozen, L & 15.4 & 0 & 0.5 & 0.5 & 16 \\
 & Fine-tuned, L & 11.3 & 378 & 0.6 & 0.5 & 390 \\
 & MMView $K$=0, L & 18.3 & 0 & 14.0 & 1.4 & 34 \\
 & MMView $K$=4, L & 18.3 & 205 & 14.6 & 1.4 & 239 \\
 & MMView $K$=8, L & 18.3 & 205 & 13.9 & 1.4 & 238 \\
\bottomrule
\end{tabular}

%% file: main.bbl
\begin{thebibliography}{43}
\providecommand{\natexlab}[1]{#1}
\providecommand{\url}[1]{\texttt{#1}}
\expandafter\ifx\csname urlstyle\endcsname\relax
  \providecommand{\doi}[1]{doi: #1}\else
  \providecommand{\doi}{doi: \begingroup \urlstyle{rm}\Url}\fi

\bibitem[{Mercari}(2018)]{kaggle_mercari}
{Mercari}.
\newblock {Mercari Price Suggestion Challenge}.
\newblock Kaggle competition, \url{https://www.kaggle.com/competitions/mercari-price-suggestion-challenge}, 2018.

\bibitem[{Avito}(2018)]{kaggle_avito}
{Avito}.
\newblock {Avito Demand Prediction Challenge}.
\newblock Kaggle competition, \url{https://www.kaggle.com/competitions/avito-demand-prediction}, 2018.

\bibitem[{PetFinder.my}(2019)]{kaggle_petfinder}
{PetFinder.my}.
\newblock {PetFinder.my Adoption Prediction}.
\newblock Kaggle competition, \url{https://www.kaggle.com/competitions/petfinder-adoption-prediction}, 2019.

\bibitem[{H\&M Group}(2022)]{kaggle_hm}
{H\&M Group}.
\newblock {H\&M Personalized Fashion Recommendations}.
\newblock Kaggle competition, \url{https://www.kaggle.com/competitions/h-and-m-personalized-fashion-recommendations}, 2022.

\bibitem[Hu et~al.(2021)Hu, Shen, Wallis, Allen-Zhu, Li, Wang, Wang, and Chen]{lora2021}
Edward~J. Hu, Yelong Shen, Phillip Wallis, Zeyuan Allen-Zhu, Yuanzhi Li, Shean Wang, Lu~Wang, and Weizhu Chen.
\newblock {LoRA: Low-Rank Adaptation of Large Language Models}.
\newblock \emph{arXiv preprint arXiv:2106.09685}, 2021.

\bibitem[Yosinski et~al.(2014)Yosinski, Clune, Bengio, and Lipson]{yosinski2014transferable}
Jason Yosinski, Jeff Clune, Yoshua Bengio, and Hod Lipson.
\newblock {How transferable are features in deep neural networks?}
\newblock In \emph{Advances in Neural Information Processing Systems}, 2014.

\bibitem[Peters et~al.(2019)Peters, Ruder, and Smith]{peters2019tune}
Matthew~E. Peters, Sebastian Ruder, and Noah~A. Smith.
\newblock To tune or not to tune? adapting pretrained representations to diverse tasks.
\newblock In \emph{Proceedings of the 4th Workshop on Representation Learning for NLP (RepL4NLP-2019)}, pages 7--14, 2019.

\bibitem[Arazi et~al.(2026)Arazi, Shapira, Grunblat, Ventura, Hoffer, Blayer, Holzm{\"u}ller, Purucker, Varoquaux, Hutter, and Reichart]{multabench2026}
Alan Arazi, Eilam Shapira, Shoham Grunblat, Mor Ventura, Elad Hoffer, Gioia Blayer, David Holzm{\"u}ller, Lennart Purucker, Ga{\"e}l Varoquaux, Frank Hutter, and Roi Reichart.
\newblock {MulTaBench: Benchmarking Multimodal Tabular Learning with Text and Image}.
\newblock \emph{arXiv preprint arXiv:2605.10616}, 2026.

\bibitem[Kornblith et~al.(2019)Kornblith, Norouzi, Lee, and Hinton]{kornblith2019similarity}
Simon Kornblith, Mohammad Norouzi, Honglak Lee, and Geoffrey Hinton.
\newblock Similarity of neural network representations revisited.
\newblock In \emph{International Conference on Machine Learning (ICML)}, pages 3519--3529, 2019.

\bibitem[Mehrer et~al.(2020)Mehrer, Spoerer, Kriegeskorte, and Kietzmann]{mehrer2020individual}
Johannes Mehrer, Courtney~J. Spoerer, Nikolaus Kriegeskorte, and Tim~C. Kietzmann.
\newblock Individual differences among deep neural network models.
\newblock \emph{Nature Communications}, 11:\penalty0 5725, 2020.

\bibitem[Shi et~al.(2021)Shi, Mueller, Erickson, Li, and Smola]{shi2021multimodal}
Xingjian Shi, Jonas Mueller, Nick Erickson, Mu~Li, and Alexander~J. Smola.
\newblock Benchmarking multimodal {AutoML} for tabular data with text fields.
\newblock In \emph{Proceedings of the Neural Information Processing Systems Track on Datasets and Benchmarks}, volume~1, 2021.

\bibitem[Kim et~al.(2024)Kim, Grinsztajn, and Varoquaux]{kim2024carte}
Myung~Jun Kim, L{\'e}o Grinsztajn, and Ga{\"e}l Varoquaux.
\newblock {CARTE}: Pretraining and transfer for tabular learning.
\newblock In \emph{Proceedings of the 41st International Conference on Machine Learning ({ICML})}, volume 235 of \emph{Proceedings of Machine Learning Research}, pages 23843--23866. PMLR, 2024.

\bibitem[Arazi et~al.(2025)Arazi, Shapira, and Reichart]{arazi2025tabstar}
Alan Arazi, Eilam Shapira, and Roi Reichart.
\newblock {TabSTAR}: A tabular foundation model for tabular data with text fields.
\newblock In \emph{Advances in Neural Information Processing Systems ({NeurIPS})}, volume~38, 2025.

\bibitem[Spinaci et~al.(2025)Spinaci, Polewczyk, Schambach, and Thelin]{spinaci2025contexttab}
Marco Spinaci, Marek Polewczyk, Maximilian Schambach, and Sam Thelin.
\newblock {ConTextTab}: A semantics-aware tabular in-context learner.
\newblock In \emph{Advances in Neural Information Processing Systems ({NeurIPS})}, volume~38, 2025.

\bibitem[Bergstr{\"o}m et~al.(2026)Bergstr{\"o}m, Mehrotra, and Krishnan]{comet2026}
Herman Bergstr{\"o}m, Aditya Mehrotra, and Rahul~G. Krishnan.
\newblock {Modular Multimodal Classification Without Fine-Tuning: A Simple Compositional Approach}.
\newblock \emph{arXiv preprint arXiv:2605.20674}, 2026.

\bibitem[Kim et~al.(2026)Kim, Song, and Kim]{mmpfn2026}
Wall Kim, Chaeyoung Song, and Hanul Kim.
\newblock {MultiModalPFN: Extending Prior-Data Fitted Networks for Multimodal Tabular Learning}.
\newblock \emph{arXiv preprint arXiv:2602.20223}, 2026.

\bibitem[Grinsztajn et~al.(2023)Grinsztajn, Oyallon, Kim, and Varoquaux]{grinsztajn2023vectorizing}
L{\'e}o Grinsztajn, Edouard Oyallon, Myung~Jun Kim, and Ga{\"e}l Varoquaux.
\newblock Vectorizing string entries for data processing on tables: When are larger language models better?
\newblock \emph{arXiv preprint arXiv:2312.09634}, 2023.

\bibitem[Kumar et~al.(2022{\natexlab{a}})Kumar, Raghunathan, Jones, Ma, and Liang]{kumar2022finetuning}
Ananya Kumar, Aditi Raghunathan, Robbie Jones, Tengyu Ma, and Percy Liang.
\newblock Fine-tuning can distort pretrained features and underperform out-of-distribution.
\newblock In \emph{International Conference on Learning Representations}, 2022{\natexlab{a}}.

\bibitem[Tian et~al.(2023)Tian, He, Dai, Ma, Liu, and Kira]{tian2023tpgm}
Junjiao Tian, Zecheng He, Xiaoliang Dai, Chih-Yao Ma, Yen-Cheng Liu, and Zsolt Kira.
\newblock Trainable projected gradient method for robust fine-tuning.
\newblock In \emph{IEEE/CVF Conference on Computer Vision and Pattern Recognition}, pages 7836--7845, 2023.

\bibitem[Kumar et~al.(2022{\natexlab{b}})Kumar, Ma, Liang, and Raghunathan]{kumar2022calibrated}
Ananya Kumar, Tengyu Ma, Percy Liang, and Aditi Raghunathan.
\newblock Calibrated ensembles can mitigate accuracy tradeoffs under distribution shift.
\newblock In \emph{Uncertainty in Artificial Intelligence}, 2022{\natexlab{b}}.

\bibitem[Wortsman et~al.(2022{\natexlab{a}})Wortsman, Ilharco, Kim, Li, Kornblith, Roelofs, Lopes, Hajishirzi, Farhadi, Namkoong, and Schmidt]{wortsman2022robust}
Mitchell Wortsman, Gabriel Ilharco, Jong~Wook Kim, Mike Li, Simon Kornblith, Rebecca Roelofs, Raphael~Gontijo Lopes, Hannaneh Hajishirzi, Ali Farhadi, Hongseok Namkoong, and Ludwig Schmidt.
\newblock Robust fine-tuning of zero-shot models.
\newblock In \emph{IEEE/CVF Conference on Computer Vision and Pattern Recognition}, pages 7959--7971, 2022{\natexlab{a}}.

\bibitem[Wortsman et~al.(2022{\natexlab{b}})Wortsman, Ilharco, Gadre, Roelofs, Gontijo-Lopes, Morcos, Namkoong, Farhadi, Carmon, Kornblith, and Schmidt]{wortsman2022soups}
Mitchell Wortsman, Gabriel Ilharco, Samir~Ya Gadre, Rebecca Roelofs, Raphael Gontijo-Lopes, Ari~S. Morcos, Hongseok Namkoong, Ali Farhadi, Yair Carmon, Simon Kornblith, and Ludwig Schmidt.
\newblock Model soups: Averaging weights of multiple fine-tuned models improves accuracy without increasing inference time.
\newblock In \emph{International Conference on Machine Learning}, 2022{\natexlab{b}}.

\bibitem[Ram{\'e} et~al.(2023)Ram{\'e}, Ahuja, Zhang, Cord, Bottou, and Lopez-Paz]{rame2023ratatouille}
Alexandre Ram{\'e}, Kartik Ahuja, Jianyu Zhang, Matthieu Cord, L{\'e}on Bottou, and David Lopez-Paz.
\newblock Model ratatouille: Recycling diverse models for out-of-distribution generalization.
\newblock In \emph{International Conference on Machine Learning}, 2023.

\bibitem[Roh et~al.(2024)Roh, Liu, Gui, Yuan, Tang, Whang, Liu, Bi, Hong, Chi, and Zhao]{roh2024levi}
Yuji Roh, Qingyun Liu, Huan Gui, Zhe Yuan, Yujin Tang, Steven~Euijong Whang, Liang Liu, Shuchao Bi, Lichan Hong, Ed~H. Chi, and Zhe Zhao.
\newblock {LEVI}: Generalizable fine-tuning via layer-wise ensemble of different views.
\newblock In \emph{International Conference on Machine Learning}, 2024.

\bibitem[Ye et~al.(2025)Ye, Li, Hu, Lan, Sha, Zhang, Duan, Zuo, Lu, Zhou, and Tang]{ye2023mlora}
Zhengmao Ye, Dengchun Li, Zetao Hu, Tingfeng Lan, Jian Sha, Shicong Zhang, Lei Duan, Jie Zuo, Hui Lu, Yuanchun Zhou, and Mingjie Tang.
\newblock {mLoRA}: Fine-tuning {LoRA} adapters via highly-efficient pipeline parallelism in multiple {GPUs}.
\newblock \emph{Proceedings of the VLDB Endowment}, 18\penalty0 (6):\penalty0 1948--1961, 2025.
\newblock \doi{10.14778/3725688.3725718}.

\bibitem[Sheng et~al.(2024)Sheng, Cao, Li, Hooper, Lee, Yang, Chou, Zhu, Zheng, Keutzer, Gonzalez, and Stoica]{sheng2024slora}
Ying Sheng, Shiyi Cao, Dacheng Li, Coleman Hooper, Nicholas Lee, Shuo Yang, Christopher Chou, Banghua Zhu, Lianmin Zheng, Kurt Keutzer, Joseph~E. Gonzalez, and Ion Stoica.
\newblock {S-LoRA}: Serving thousands of concurrent {LoRA} adapters.
\newblock In \emph{Proceedings of Machine Learning and Systems ({MLSys})}, volume~6, pages 296--311, 2024.

\bibitem[Chen et~al.(2024)Chen, Ye, Wu, Zhuo, Ceze, and Krishnamurthy]{chen2024punica}
Lequn Chen, Zihao Ye, Yongji Wu, Danyang Zhuo, Luis Ceze, and Arvind Krishnamurthy.
\newblock Punica: Multi-tenant {LoRA} serving.
\newblock In \emph{Proceedings of Machine Learning and Systems ({MLSys})}, volume~6, pages 1--13, 2024.

\bibitem[Wang et~al.(2023{\natexlab{a}})Wang, Aitchison, and Rudolph]{wang2023lora}
Xi~Wang, Laurence Aitchison, and Maja Rudolph.
\newblock {LoRA} ensembles for large language model fine-tuning.
\newblock \emph{arXiv preprint arXiv:2310.00035}, 2023{\natexlab{a}}.

\bibitem[M{\"u}hlematter et~al.(2026)M{\"u}hlematter, Halbheer, Becker, Narnhofer, Aasen, Schindler, and Turkoglu]{halbheer2024lora}
Dominik~J. M{\"u}hlematter, Michelle Halbheer, Alexander Becker, Dominik Narnhofer, Helge Aasen, Konrad Schindler, and Mehmet~Ozgur Turkoglu.
\newblock {LoRA-Ensemble}: Efficient uncertainty modelling for self-attention networks.
\newblock \emph{Transactions on Machine Learning Research}, 2026.
\newblock URL \url{https://openreview.net/forum?id=yhXXmOMpSQ}.

\bibitem[He et~al.(2021)He, Li, Soltanolkotabi, and Avestimehr]{he2021pipetransformer}
Chaoyang He, Shen Li, Mahdi Soltanolkotabi, and Salman Avestimehr.
\newblock {PipeTransformer: Automated Elastic Pipelining for Distributed Training of Transformers}.
\newblock In \emph{International Conference on Machine Learning}, 2021.

\bibitem[Wang et~al.(2023{\natexlab{b}})Wang, Sun, Chen, Lai, and Chowdhury]{wang2023egeria}
Yiding Wang, Decang Sun, Kai Chen, Fan Lai, and Mosharaf Chowdhury.
\newblock {Egeria: Efficient DNN Training with Knowledge-Guided Layer Freezing}.
\newblock In \emph{Proceedings of the European Conference on Computer Systems (EuroSys)}, 2023{\natexlab{b}}.

\bibitem[Sung et~al.(2022)Sung, Cho, and Bansal]{sung2022lst}
Yi-Lin Sung, Jaemin Cho, and Mohit Bansal.
\newblock {LST}: Ladder side-tuning for parameter and memory efficient transfer learning.
\newblock In \emph{Advances in Neural Information Processing Systems ({NeurIPS})}, volume~35, 2022.

\bibitem[Wolpert(1992)]{wolpert1992stacked}
David~H. Wolpert.
\newblock Stacked generalization.
\newblock \emph{Neural Networks}, 5\penalty0 (2):\penalty0 241--259, 1992.

\bibitem[Breiman(1996)]{breiman1996stacked}
Leo Breiman.
\newblock Stacked regressions.
\newblock \emph{Machine Learning}, 24\penalty0 (1):\penalty0 49--64, 1996.

\bibitem[Chernozhukov et~al.(2018)Chernozhukov, Chetverikov, Demirer, Duflo, Hansen, Newey, and Robins]{chernozhukov2018double}
Victor Chernozhukov, Denis Chetverikov, Mert Demirer, Esther Duflo, Christian Hansen, Whitney Newey, and James Robins.
\newblock Double/debiased machine learning for treatment and structural parameters.
\newblock \emph{The Econometrics Journal}, 21\penalty0 (1):\penalty0 C1--C68, 2018.

\bibitem[{Prior Labs}(2026)]{tabpfn35}
{Prior Labs}.
\newblock {TabPFN-3.5: Technical Report}.
\newblock \emph{arXiv preprint arXiv:2609.17895}, 2026.

\bibitem[Qu et~al.(2026{\natexlab{a}})Qu, Holzm{\"u}ller, Varoquaux, and Le~Morvan]{tabiclv2}
Jingang Qu, David Holzm{\"u}ller, Ga{\"e}l Varoquaux, and Marine Le~Morvan.
\newblock {TabICLv2: A Better, Faster, Scalable, and Open Tabular Foundation Model}.
\newblock \emph{arXiv preprint arXiv:2602.11139}, 2026{\natexlab{a}}.

\bibitem[Qu et~al.(2026{\natexlab{b}})]{kumotabular2026}
Jingang Qu et~al.
\newblock {NVIDIA Kumo Tabular: Pushing the Accuracy--Efficiency Frontier for Tabular Prediction}.
\newblock \emph{arXiv preprint arXiv:2611.23001}, 2026{\natexlab{b}}.

\bibitem[Wang et~al.(2022)Wang, Yang, Huang, Jiao, Yang, Jiang, Majumder, and Wei]{e5}
Liang Wang, Nan Yang, Xiaolong Huang, Binxing Jiao, Linjun Yang, Daxin Jiang, Rangan Majumder, and Furu Wei.
\newblock {Text Embeddings by Weakly-Supervised Contrastive Pre-training}.
\newblock \emph{arXiv preprint arXiv:2212.03533}, 2022.

\bibitem[{Meta AI}(2025)]{dinov3}
{Meta AI}.
\newblock {DINOv3}, 2025.

\bibitem[Shapira et~al.(2026)Shapira, Arazi, Grunblat, and Reichart]{lighttar2026}
Eilam Shapira, Alan Arazi, Shoham Grunblat, and Roi Reichart.
\newblock {LightTAR: Light and Fast Target-Aware Representations for Multimodal Tabular Learning}.
\newblock \emph{arXiv preprint arXiv:2611.17600}, 2026.

\bibitem[{Nums AI}(2026)]{causilo15}
{Nums AI}.
\newblock {Causilo 1.5 Technical Report}.
\newblock \emph{arXiv preprint arXiv:2612.08668}, 2026.

\bibitem[Krogh and Vedelsby(1995)]{krogh1995neural}
Anders Krogh and Jesper Vedelsby.
\newblock Neural network ensembles, cross validation, and active learning.
\newblock In G.~Tesauro, D.~Touretzky, and T.~Leen, editors, \emph{Advances in Neural Information Processing Systems}, volume~7, pages 231--238. MIT Press, 1995.

\end{thebibliography}
